\documentclass[10pt,letterpaper,twocolumn]{article}
\usepackage[table]{xcolor}
\usepackage{preprint}
\usepackage[T1]{fontenc}
\usepackage{amsmath,amssymb,graphicx,booktabs,cite,url,microtype,etoolbox}
\usepackage[font=small,labelfont=bf]{caption}
\usepackage[hidelinks]{hyperref}
\makeatletter
\patchcmd{\@maketitle}{Preprint, compiled \today}{Preprint}{}{}
\makeatother
\hypersetup{pdftitle={TASC: Trajectory-Aware Spatiotemporally Coherent Scene Evolution in Plan-Conditioned Driving World Models},pdfauthor={Tao An, Shuaiyan Liu, Wensheng Jin, Tao Xie, Lijun Zhao, Ruifeng Li}}
\title{TASC: Trajectory-Aware Spatiotemporally Coherent Scene Evolution in Plan-Conditioned Driving World Models}
\author{Tao~An, Shuaiyan~Liu, Wensheng~Jin, Tao~Xie, Lijun~Zhao, and Ruifeng~Li\\[2pt]
  \normalfont Harbin Institute of Technology\textsuperscript{*}\\
  {\normalfont\footnotesize \href{mailto:25b308011@stu.hit.edu.cn}{\nolinkurl{25b308011@stu.hit.edu.cn}}, \href{mailto:24S008067@stu.hit.edu.cn}{\nolinkurl{24S008067@stu.hit.edu.cn}}, \href{mailto:24s008091@stu.hit.edu.cn}{\nolinkurl{24s008091@stu.hit.edu.cn}},}\\
  {\normalfont\footnotesize \href{mailto:xietao1997@hit.edu.cn}{\nolinkurl{xietao1997@hit.edu.cn}}, \href{mailto:zhaolj@hit.edu.cn}{\nolinkurl{zhaolj@hit.edu.cn}}, and \href{mailto:lrf100@hit.edu.cn}{\nolinkurl{lrf100@hit.edu.cn}}}\\
  {\normalfont\footnotesize (Tao An and Shuaiyan Liu contributed equally.) \href{mailto:lrf100@hit.edu.cn}{Ruifeng Li} is the corresponding author.}}
\begin{document}
\raggedbottom
\twocolumn[{\begin{@twocolumnfalse}
\maketitle
\begin{abstract}
Unlike existing controllable video generation for autonomous driving, plan-conditioned driving world models must not only follow intended ego motion but also preserve the geometry and semantics of evolving scenes during generation. We revisit this problem in mainstream latent video diffusion frameworks and identify two limitations: sparse trajectory conditions are usually injected only as global controls, making it difficult to impose fine-grained motion constraints aligned with future frames; as future frames move farther from the initial observation during rollout, scene content is prone to deformation and drift under insufficient persistent appearance-structure constraints. To address this, we propose Time-Aligned Trajectory Conditioning, which encodes sparse future waypoints into dense per-frame motion tokens and injects them into temporal attention to strengthen frame-wise control of future scene evolution by the planned trajectory. We further propose Salient Scene Memory Evolution, which extracts compact memory slots for salient semantic-spatial patterns from conditioning-frame representations and evolves them recurrently under the same trajectory signal to improve scene-level temporal coherence. Experiments show that our method improves both video generation quality and adherence to planned ego trajectories. The TASC code is available at \url{https://github.com/Dovisya/TASC}.
\end{abstract}
\vspace{0.8em}
\end{@twocolumnfalse}}]
\begingroup
\renewcommand{\thefootnote}{\fnsymbol{footnote}}
\footnotetext[1]{This work was supported in part by the Key Laboratory of Cognitive Intelligence and Content Security, Ministry of Education (Grant No.~10120261103, Harbin Institute of Technology); in part by the Postdoctoral Fellowship Program of CPSF under Grant No.~GZC20252736; and in part by Self-Planned Task (No.~SKLRS202610B) of State Key Laboratory of Robotics and Systems (HIT).}
\endgroup

\section{Introduction}
Driving world models aim to predict future observations under the coupled dynamics of the ego vehicle and the surrounding scene. In autonomous driving, this capability is valuable not only for video prediction itself, but also for safety assessment, planning validation, counterfactual reasoning, and closed-loop simulation. Recent works have therefore begun to formulate autonomous driving as controllable future generation or world modeling, ranging from real-world driving video prediction and planning-oriented rollout to panoramic, multi-view, 4D scene generation, scene reconstruction for driving simulation, closed-loop generative simulation, and systematic driving-world-model benchmarking~\cite{wang2023drivedreamer,wang2023drivewm,gao2024vista,min2024driveworld,zheng2024genad,wen2024panacea,li2024drivingdiffusion,lu2024wovogen,yang2024drivearena,zhou2026drivinggen,jiang2026dive,tian2026hfrs}.
Despite the substantial progress of latent video diffusion models in generation fidelity, they still struggle to satisfy two requirements simultaneously: future predictions should be stably controlled by the intended ego plan, while scene content should remain semantically and structurally coherent over time.

\begin{figure}[!t]
\centering
\includegraphics[width=\columnwidth]{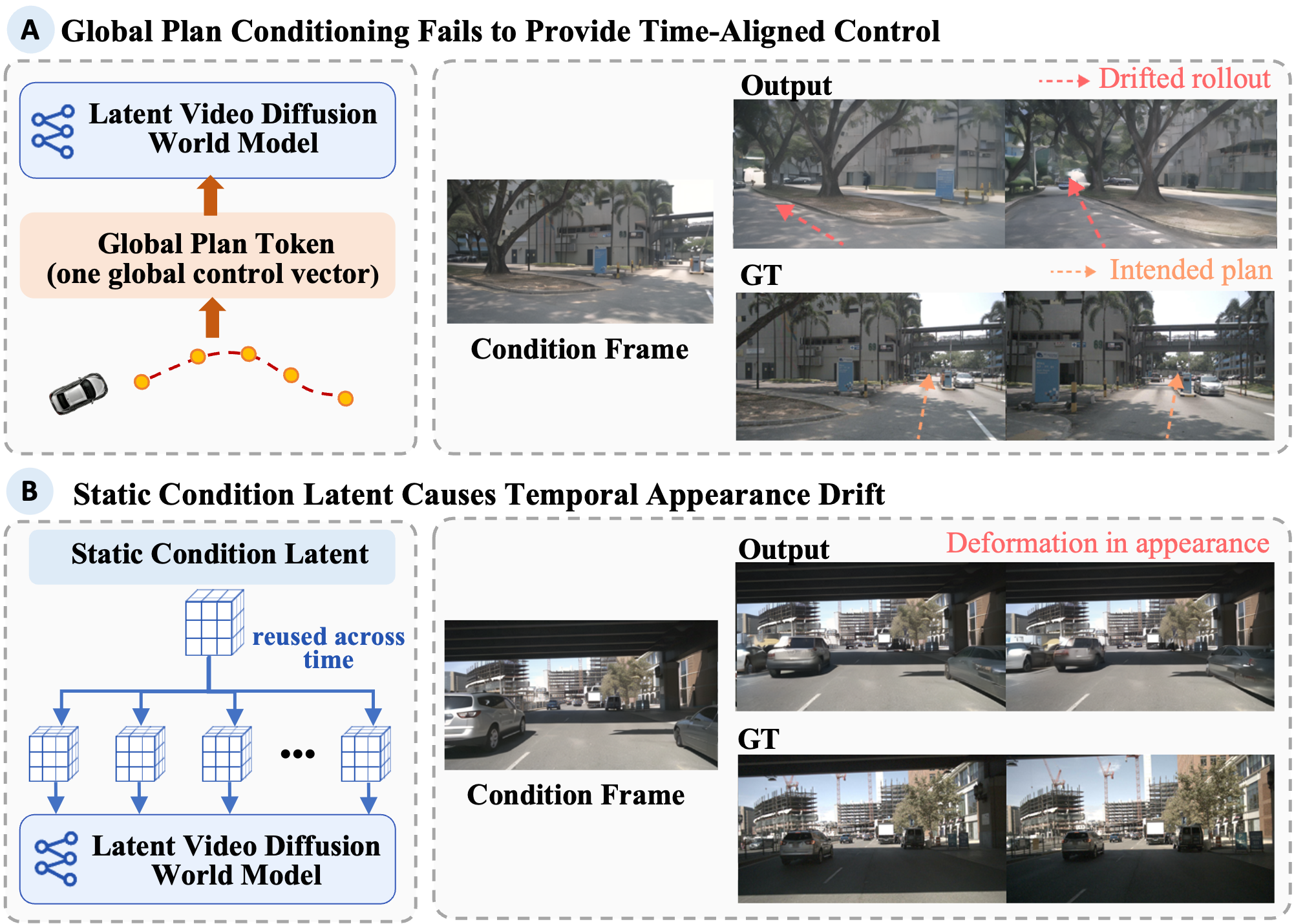}
\caption{Motivating limitations in plan-conditioned latent video diffusion world models. (A) Injecting future trajectory as a single global plan token provides weak temporal control and can lead to rollout drift away from the intended plan. (B) The initial conditioning latent provides an appearance prior, but long-horizon rollout can still deform salient scene content when persistent appearance-structure constraints are insufficient.}
\label{fig:intro_vis}
\end{figure}

This challenge is particularly evident in plan-conditioned driving prediction, as illustrated in Fig.~\ref{fig:intro_vis}. An upstream planner or trajectory generator can provide future ego waypoints as a compact description of intended motion, but simply injecting such signals as a global control vector is often insufficient. The model may capture the coarse motion trend while failing to align each future frame with the temporal evolution implied by the trajectory, leading to drifted rollout. Meanwhile, the conditioning-frame latent provides a useful appearance prior for latent diffusion, but long-horizon prediction progressively moves away from the initial observation due to ego motion, viewpoint change, and scene dynamics. Without persistent constraints on salient semantic-spatial patterns, vehicles, lane structures, road regions, and background contours may deform, drift, or lose visual consistency during generation.

In this paper, we revisit this problem on top of the UniFuture framework~\cite{liang2025unifuture} and introduce two modifications for plan-conditioned future video generation. First, we propose \emph{Time-Aligned Trajectory Conditioning} (TATC), which constructs a temporally aligned and enriched trajectory representation by converting sparse future waypoints into dense frame-wise motion tokens, enabling more accurate plan-based world-model rollout. Second, we propose \emph{Salient Scene Memory Evolution} (SSME), which extracts compact memory slots for salient scene patterns from conditioning-frame representations and evolves them over time under the same trajectory signal, preserving the spatiotemporal coherence of salient scene content during rollout.

Specifically, our first contribution, TATC, converts sparse trajectory waypoints into per-frame control tokens and injects them into temporal attention. As a result, trajectory is no longer treated merely as a coarse global hint, but instead serves as an explicit temporal control signal aligned with future frame evolution. This strengthens the model's ability to follow planned ego motion and improves motion-consistent future prediction.
Building on the temporal control introduced above, our second contribution, SSME, addresses the degradation of salient scene structures and semantic patterns over long horizons. We extract compact salient scene memory slots from conditioning-frame latent representations, evolve them recurrently under the same trajectory-driven dynamics, and inject the resulting memory context into diffusion. This design provides persistent memory constraints throughout rollout, thereby improving the spatiotemporal coherence of scene content.

Experiments show that TASC generates higher-quality driving videos and follows the planned ego trajectory more accurately. In ablation studies, frame-wise trajectory conditioning and evolving scene memory each improve video quality, with the strongest results when combined. These gains persist across prediction horizons and in zero-shot transfer from nuScenes to Waymo, demonstrating robustness to changes in sequence length and driving domain.
Our main contributions are summarized below.
\begin{itemize}
    \item TATC converts sparse ego waypoints into frame-wise motion tokens that guide video generation through temporal attention.
    \item SSME updates memory slots from the observed frame along the planned trajectory to preserve salient appearance and layout cues during rollout.
    \item Experiments on nuScenes and Waymo show improved video generation quality. Visual odometry on generated nuScenes clips also shows closer adherence to ground truth ego trajectories.
\end{itemize}

\section{Related Work}

\textbf{Controllable Video Generation for Driving Scenes.}
Research on driving video generation has gradually evolved from generic scene synthesis toward structured world modeling for autonomy. Early recent driving world models such as GAIA-1~\cite{hu2023gaia1} and DriveDreamer~\cite{wang2023drivedreamer} established the feasibility of generating realistic future driving videos directly from real-world data, while introducing action or traffic-structure conditioning to improve controllability. Follow-up work such as DriveDreamer-2~\cite{zhao2024drivedreamer2} further expanded this line by enabling user-customized generation through language-guided interfaces and stronger multi-view consistency. Panacea~\cite{wen2024panacea} focuses on panoramic driving data generation, emphasizing consistency with scene annotations and coherence across views. Related generative world-model and street-scene synthesis studies, such as WorldDreamer~\cite{wang2024worlddreamer} and MagicDrive3D~\cite{gao2024magicdrive3d}, further show that controllable video generation can support broader dynamic-world modeling and view-consistent street-scene construction. These methods made an important conceptual shift: generated video was no longer treated only as visual content, but as an editable proxy for the evolving driving world.

\textbf{Driving World Models for Planning and Simulation.}
Another branch places more emphasis on generation as a predictive mechanism for driving rather than only as a controllable renderer. Drive-WM~\cite{wang2023drivewm} connects multiview future forecasting with planning by rolling out maneuver-conditioned futures and evaluating them through learned rewards. Vista~\cite{gao2024vista} focuses on making driving world models simultaneously generalizable, high-fidelity, and flexible in control, which directly addresses the gap between visually plausible generation and planning-useful prediction. More recent systems further extend generative driving models toward closed-loop simulation and broader benchmark-driven evaluation, as in DriveArena~\cite{yang2024drivearena} and DrivingGen~\cite{zhou2026drivinggen}. VecSIM~\cite{zhou2026vecsim} uses reconstructed urban scenes as reinforcement learning environments for evaluating driving policies. Taken together, these works move the field from unconditional driving video synthesis toward future generation that is structured, controllable, measurable, and operationally meaningful.

\textbf{Unified Driving World Models and Generative Decision-Making.}
Recent methods also increasingly blur the boundary between world modeling and end-to-end driving. UniFuture~\cite{liang2025unifuture} integrates future generation and perception in a shared 4D formulation, explicitly coupling appearance prediction with geometric understanding. HERMES~\cite{zhou2025hermes} and DriveX~\cite{shi2025drivex} also point toward unified driving world models that combine scene understanding, future evolution, and generalizable representations. In parallel, generative decision models such as GenAD~\cite{zheng2024genad} and GAD~\cite{sun2024gad} reinterpret autonomous driving itself as a generative modeling problem, aiming to unify scene evolution, interaction reasoning, and planning under learned latent dynamics rather than hand-engineered downstream modules. Our work is positioned in this context: we remain in the planning-conditioned world-model setting, but focus on strengthening temporal controllability and scene-content coherence inside the generative process itself.

\begin{figure*}[t]
\centering
\includegraphics[width=\textwidth]{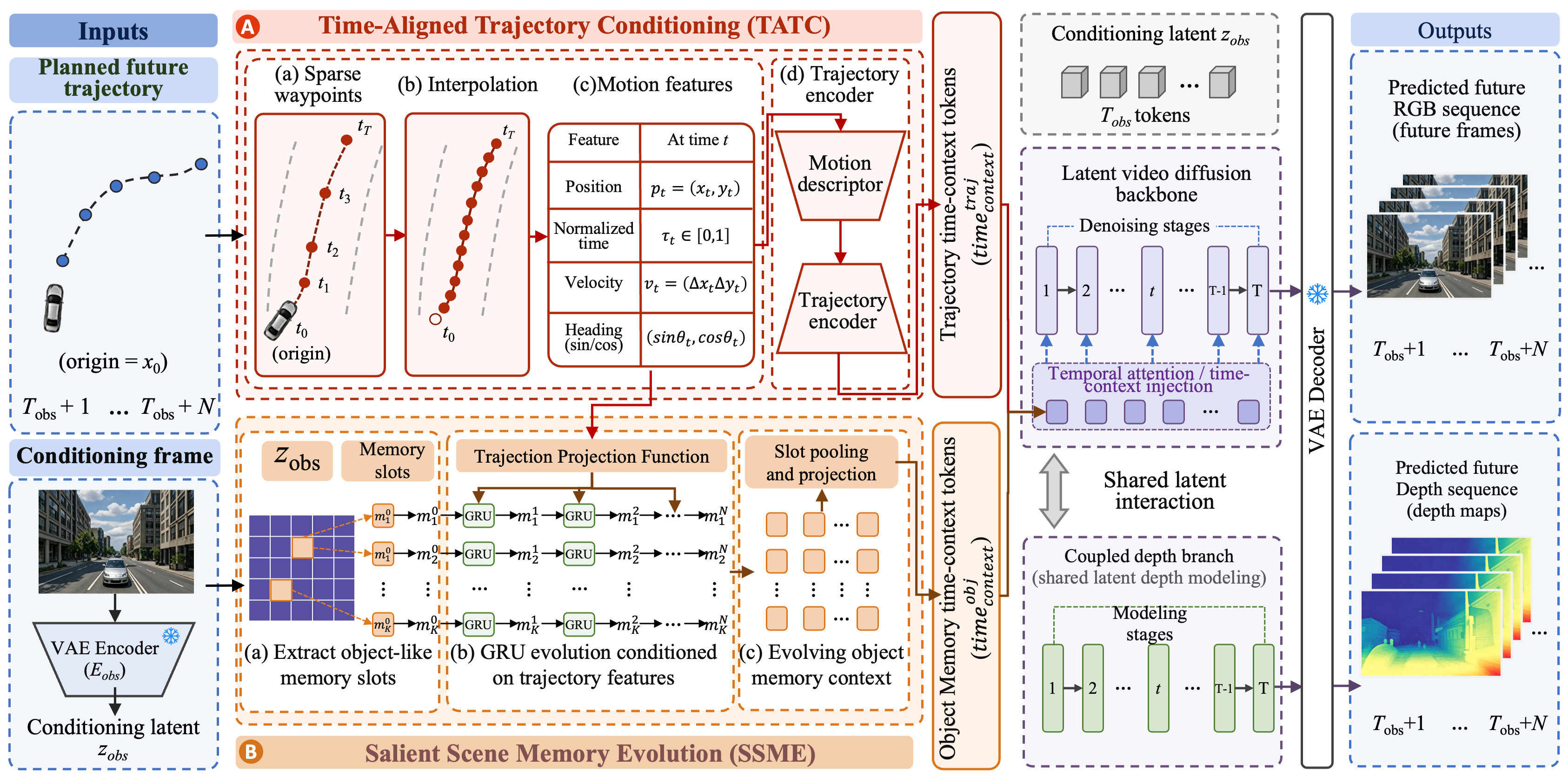}
\caption{Overview of the proposed plan-conditioned driving world model. Given an observed driving context and a future ego trajectory, the model predicts future scene evolution in a latent video diffusion space. The core component, Time-Aligned Trajectory Conditioning, converts sparse future waypoints into dense frame-wise trajectory tokens and injects them into temporal attention, enabling plan-aligned control over future frames. Salient Scene Memory Evolution is introduced as a compact auxiliary branch that evolves salient scene memory under the same trajectory signal, improving the coherence of salient scene content during rollout.}
\label{fig:pipeline}
\end{figure*}

\section{Method}

\subsection{Problem Setup}

We study a planning-conditioned driving world model. Let $T$ denote the total number of frames including the observation. Given an observed frame $x_0$ and a future ego trajectory $\tau = \{w_i\}_{i=1}^{K}$ provided by an upstream planner, the goal is to jointly model future visual observations $x_{1:T-1}$ and their corresponding depth predictions $d_{1:T-1}$ conditioned on both appearance and intended motion:
\begin{equation}
    p(x_{1:T-1}, d_{1:T-1}\mid x_0, \tau).
\end{equation}
The future video is generated in a latent diffusion space. Let $\mathcal{E}$ denote the fixed first-stage encoder and let $z_t = \mathcal{E}(x_t)$ be the latent of frame $x_t$. The denoising U-Net models future latent dynamics $\{z_t\}_{t=1}^{T-1}$ under the conditioning of the observed scene and planned ego motion, while a geometry-aware perception branch predicts the corresponding future depth sequence from the shared latent representation.

Under this formulation, we introduce two trajectory-aware components to strengthen planning-conditioned future prediction. Time-Aligned Trajectory Conditioning converts sparse future waypoints into dense frame-wise control tokens and injects them into temporal attention, while Salient Scene Memory Evolution maintains an evolving memory context for salient semantic-spatial patterns under the same trajectory signal. The overall framework is shown in Fig.~\ref{fig:pipeline}.

\subsection{Time-Aligned Trajectory Conditioning}

The first limitation we address is that sparse future trajectory is too weak when injected only as a static global condition. Rather than discarding the original global trajectory embedding, we retain it and augment the model with an explicit frame-wise temporal signal. Starting from the origin and the future waypoints, we linearly interpolate a dense sequence of per-frame positions $\{p_t\}_{t=0}^{T-1}$. For each future step, we construct a motion descriptor containing normalized position, normalized time index, instantaneous velocity, and heading encoded by sine and cosine:
\begin{equation}
    g_t = \left[\frac{p_t}{s}, \frac{t}{T-1}, \frac{p_t - p_{t-1}}{s}, \sin\theta_t, \cos\theta_t \right],
\end{equation}
where $s$ is a spatial normalization constant and $\theta_t$ is computed from the velocity direction. We set the initial displacement to zero and use zero heading whenever the displacement is zero.

These per-frame motion descriptors are mapped by a multilayer perceptron into a time-aligned trajectory context sequence
\begin{equation}
    C^{\text{traj}} = \{c_t^{\text{traj}}\}_{t=0}^{T-1}, \quad c_t^{\text{traj}} \in \mathbb{R}^{d}.
\end{equation}
In implementation, this mapping is realized as an additional trajectory-time branch inside the conditioner. The base conditioner models the basic generation conditions, while our branch only adds the frame-indexed trajectory context $C^{\text{traj}}$ as a complementary temporal control signal. The diffusion wrapper then serves as the interface between the conditioner and the denoising U-Net: it aligns the trajectory condition with the video temporal dimension and forwards it to the temporal attention blocks. Each frame query carries a temporal position embedding and attends to the visual context and all time-stamped trajectory tokens, learning a soft alignment across frames. As a result, the trajectory condition becomes an explicit plan-dependent schedule that guides how motion should evolve over future frames.

This design changes the role of trajectory from a weak side input into a first-class control signal for future dynamics. In contrast to a single global embedding, the model now receives a frame-aligned representation of ego motion, which is especially important in driving scenes containing turns, acceleration changes, and viewpoint-dependent scene deformation. By explicitly introducing trajectory-aware motion features into temporal attention, the model achieves finer frame-wise control of future scene evolution and more motion-consistent long-horizon prediction. Since these trajectory features act on the shared video latent dynamics, their benefits can further propagate to the depth branch deeply coupled with the diffusion backbone, thereby improving future depth prediction accuracy.

\subsection{Salient Scene Memory Evolution}
Although Time-Aligned Trajectory Conditioning improves motion controllability, long-horizon rollout still suffers from the degradation of salient scene structures. STAM~\cite{chang2023stam} uses spatiotemporal attention over past states to build memory for video prediction. In conditional latent diffusion, the observation latent provides an important appearance anchor for generation. However, as future frames move farther away from the initial observation under ego motion and scene dynamics, maintaining stable local semantic-spatial patterns becomes increasingly difficult. Salient content such as vehicles, lane markings, road regions, and building contours may gradually deform, drift, or lose visual consistency during rollout. To mitigate this issue, we introduce a salient scene memory branch that extracts compact memory slots from the conditioning-frame representation and evolves these salient scene memories under the planned trajectory, providing persistent appearance-structure cues for future generation.

We directly use the conditioning-frame VAE latent that is fed into the diffusion backbone as the source representation for memory extraction. From this latent $z_0^{\text{obs}}$, we apply a $1\times1$ projection followed by a slot-based tokenization operator to obtain a compact set of salient scene memory slots:
\begin{equation}
    M_0 = \operatorname{Tok}\!\left(\operatorname{Proj}(z_0^{\text{obs}})\right), \quad
    M_0 \in \mathbb{R}^{K_m \times d_m}.
\end{equation}
Here, the tokenization operator uses learnable slot queries to softly aggregate spatial regions into compact latent summaries. These summaries tend to capture semantically and structurally salient scene patterns from the conditioning latent, such as foreground entities, lane structures, road regions, and background contours. Fig.~\ref{fig:memory_slot_vis} visualizes these spatial responses in two conditioning frames. They therefore serve as salient scene memory slots that preserve key appearance and layout information for subsequent trajectory-driven temporal evolution.

The memory slots are then evolved over time under the same frame-wise trajectory signal used by TATC. Let $h_t$ denote the trajectory feature at time $t$ after projection to the memory dimension. We update each slot recurrently with a shared gated unit:
\begin{equation}
    M_t = \operatorname{GRU}(M_{t-1}, h_t), \quad t = 1, \dots, T-1.
\end{equation}
This update keeps the identity of each slot tied to its previous state while injecting future motion intent at every step. Compared with re-encoding each frame independently, recurrent evolution provides a stronger inductive bias for temporal continuity and makes the branch explicitly model how initial latent memory should transform along the planned ego motion.

For integration with diffusion, we summarize the slot set at each time step by slot pooling followed by an output projection:
\begin{equation}
    c_t^{\text{mem}} = \phi\!\left(\frac{1}{K_m}\sum_{k=1}^{K_m} M_{t,k}\right), \quad
    C^{\text{mem}} = \{c_t^{\text{mem}}\}_{t=0}^{T-1}.
\end{equation}
The final temporal control sequence is formed by concatenating the time-aligned trajectory context and salient scene memory context along the token dimension,
\begin{equation}
    C^{\text{time}} = \left[C^{\text{traj}} ; C^{\text{mem}}\right],
\end{equation}
and is injected into the same temporal attention pathway as in the Time-Aligned Trajectory Conditioning model. In this way, the U-Net jointly receives frame-aligned motion control and evolving salient scene memory context, helping salient scene patterns remain structurally and visually stable throughout rollout.

\begin{table*}[t]
    \centering
    \caption{Main comparison with specialized generation and depth estimation models under the standard 25-frame prediction setting. Lower is better for FID, FVD, and Abs Rel. Higher is better for $\delta_1$, $\delta_2$, and $\delta_3$.}
    \label{tab:main_results}
    \scriptsize
    {\renewcommand{\arraystretch}{1.02}
    \setlength{\tabcolsep}{3pt}
    \resizebox{0.9\textwidth}{!}{%
    \begin{tabular}{lllcccccc}
    \toprule
    Method & Ref. & Resolution & FID $\downarrow$ & FVD $\downarrow$ & Abs Rel $\downarrow$ & $\delta_1$ $\uparrow$ & $\delta_2$ $\uparrow$ & $\delta_3$ $\uparrow$ \\
    \midrule
    \multicolumn{9}{c}{Only future depth estimation} \\
    \midrule
    Marigold~\cite{ke2024marigold} (0-th) & CVPR 24 & 320$\times$576 & \multicolumn{2}{c}{\smash{\raisebox{-2.3ex}{Unsupported}}} & 20.4 & 80.3 & 93.1 & 96.5 \\
    Marigold~\cite{ke2024marigold} (1-st) & CVPR 24 & 320$\times$576 & \multicolumn{2}{c}{} & 21.9 & 77.7 & 91.2 & 95.6 \\
    Marigold~\cite{ke2024marigold} (12-th) & CVPR 24 & 320$\times$576 & \multicolumn{2}{c}{} & 39.0 & 65.8 & 81.9 & 89.7 \\
    \midrule
    \multicolumn{9}{c}{Only future generation} \\
    \midrule
    DriveGAN~\cite{kim2021drivegan} & CVPR 21 & 256$\times$256 & 73.4 & 502.3 & \multicolumn{4}{c}{\smash{\raisebox{-9.1ex}{Unsupported}}} \\
    DriveDreamer~\cite{wang2023drivedreamer} & ECCV 24 & 128$\times$192 & 52.6 & 452.0 & \multicolumn{4}{c}{} \\
    WoVoGen~\cite{lu2024wovogen} & ECCV 24 & 256$\times$448 & 27.6 & 417.7 & \multicolumn{4}{c}{} \\
    DrivingDiffusion~\cite{li2024drivingdiffusion} & ECCV 24 & 512$\times$512 & 15.8 & 332.0 & \multicolumn{4}{c}{} \\
    GenAD~\cite{yang2024genad} & CVPR 24 & 256$\times$448 & 15.4 & 184.0 & \multicolumn{4}{c}{} \\
    Panacea~\cite{wen2024panacea} & CVPR 24 & 256$\times$512 & 17.0 & 139.0 & \multicolumn{4}{c}{} \\
    Drive-WM~\cite{wang2023drivewm} & CVPR 24 & 192$\times$384 & 15.2 & 122.7 & \multicolumn{4}{c}{} \\
    Vista~\cite{gao2024vista} & NeurIPS 24 & 320$\times$576 & 15.5 & 101.5 & \multicolumn{4}{c}{} \\
    \midrule
    \multicolumn{9}{c}{Unify future generation and depth estimation} \\
    \midrule
    \rowcolor[HTML]{EDF8FF}
    UniFuture~\cite{liang2025unifuture} & ICRA 26 & 320$\times$576 & 11.8 & 99.9 & 8.936 & 91.4 & 97.6 & 98.9 \\
    \rowcolor[HTML]{EDF8FF}
    Ours & -- & 320$\times$576 &\textbf{11.2}  &\textbf{78.8}  &\textbf{8.689}  &\textbf{92.1}  &\textbf{97.7}  &\textbf{98.9}  \\
    \bottomrule
    \end{tabular}%
    }
    }
\end{table*}
\subsection{Training Objective}

TASC is trained with three supervision signals: latent video denoising, coupled depth prediction, and salient scene memory evolution. The overall objective is
\begin{equation}
    \mathcal{L} = \mathcal{L}_{\mathrm{diff}} + \mathcal{L}_{\mathrm{depth}} + \mathcal{L}_{\mathrm{mem}}.
\end{equation}
We retain the backbone's denoising and depth objectives, using Depth Anything V2~\cite{yang2024depthv2} for depth supervision. For SSME, the same slot tokenizer extracts target slots from ground-truth future latents. The memory term is the mean Smooth L1 loss between predicted slots and their detached targets over future frames, weighted by \(0.1\).

The two innovations are complementary by construction. Time-Aligned Trajectory Conditioning provides explicit frame-wise control of future motion, while Salient Scene Memory Evolution supplies evolving salient scene memory constraints under that motion. Both modules are injected into the shared temporal latent pathway of the video diffusion backbone, so they improve future video generation and, through the coupled representation, also strengthen geometry-aware future prediction.

\section{Experiments}

\subsection{Experimental Setup}
\emph{Training and evaluation.} We train TASC and UniFuture on nuScenes~\cite{caesar2020nuscenes} front-camera clips at $320\times576$, using Vista initialization~\cite{gao2024vista} and a base learning rate of $5\times10^{-5}$. Training uses a 1,000-step linear warm-up and runs for up to 100 epochs. In the standard 25-frame setting, both models receive the first frame and the planned ego trajectory and predict the next 24 frames. We evaluate TASC and UniFuture on the same validation split with 50 denoising steps and identical metric implementations.

\emph{Metrics.} FID~\cite{heusel2017ttur} and FVD~\cite{unterthiner2018fvd} measure distributional differences from real frames and video clips, respectively. PSNR, SSIM~\cite{wang2004ssim}, and LPIPS~\cite{zhang2018lpips} measure fidelity to the corresponding recorded frames. For depth, we report absolute relative error (AbsRel) and threshold accuracies ($\delta_1$--$\delta_3$)~\cite{eigen2014depth} as percentages after scale-and-shift alignment to Depth Anything V2 estimates from the generated RGB frames. These metrics measure agreement between the predicted depth and the generated scene. Each $\delta_i$ gives the percentage of valid pixels for which the larger of the predicted-to-target depth ratio and its reciprocal is below $1.25^i$.

\begin{table*}[t]
    \centering
    \caption{Video generation under different planned ego motions. We evaluate perceptual quality and future fidelity under static ego motion, straight driving, and turning scenarios.}
    \label{tab:trajectory_complexity}
    \footnotesize
    {\renewcommand{\arraystretch}{1.25}
    \setlength{\tabcolsep}{2pt}
    \resizebox{\textwidth}{!}{%
    \begin{tabular}{lccccccccccccccc}
    \toprule
    Method & \multicolumn{5}{c}{Static (698 scenes)} & \multicolumn{5}{c}{Straight (4278 scenes)} & \multicolumn{5}{c}{Turning (393 scenes)} \\
    \cmidrule(lr){2-6} \cmidrule(lr){7-11} \cmidrule(lr){12-16}
        & FID $\downarrow$ & FVD $\downarrow$ & PSNR $\uparrow$ & SSIM $\uparrow$ & LPIPS $\downarrow$ & FID $\downarrow$ & FVD $\downarrow$ & PSNR $\uparrow$ & SSIM $\uparrow$ & LPIPS $\downarrow$ & FID $\downarrow$ & FVD $\downarrow$ & PSNR $\uparrow$ & SSIM $\uparrow$ & LPIPS $\downarrow$ \\
    \midrule
    UniFuture & 29.49 & 195.8 & 25.51 & 0.7701 & 0.148 & 11.2 & 102.0 & 19.53 & 0.553 & 0.323 & 28.9 &151.8 &16.95  & 0.506 &0.442  \\
    \rowcolor[HTML]{EDF8FF}
    Ours & \textbf{29.07} & \textbf{144.9} & \textbf{27.31} & \textbf{0.8133} & \textbf{0.120} & \textbf{10.9} & \textbf{91.6} & \textbf{19.71} & \textbf{0.555} & \textbf{0.312} & \textbf{28.5} & \textbf{144.6}  & \textbf{17.55} & \textbf{0.520} & \textbf{0.404} \\
    \bottomrule
    \end{tabular}%
    }
    }
\par\medskip
    \centering
    \caption{Video generation across prediction horizons. We report distribution-level video quality and full-reference fidelity metrics under short-, medium-, and long-horizon prediction settings.}
    \label{tab:prediction_horizon}
    \footnotesize
    {\renewcommand{\arraystretch}{1.25}
    \setlength{\tabcolsep}{2pt}
    \resizebox{\textwidth}{!}{%
    \begin{tabular}{lccccccccccccccc}
    \toprule
    Method & \multicolumn{5}{c}{Short (12-frame)} & \multicolumn{5}{c}{Medium (25-frame)} & \multicolumn{5}{c}{Long (50-frame)} \\
    \cmidrule(lr){2-6} \cmidrule(lr){7-11} \cmidrule(lr){12-16}
     & FID $\downarrow$ & FVD $\downarrow$ & PSNR $\uparrow$ & SSIM $\uparrow$ & LPIPS $\downarrow$ & FID $\downarrow$ & FVD $\downarrow$ & PSNR $\uparrow$ & SSIM $\uparrow$ & LPIPS $\downarrow$ & FID $\downarrow$ & FVD $\downarrow$ & PSNR $\uparrow$ & SSIM $\uparrow$ & LPIPS $\downarrow$ \\
    \midrule
    UniFuture  & 11.8 & 119.9 & 20.38 & 0.578 & 0.285 & 11.8& 99.9 & 19.54 & 0.565 & 0.330 & 15.7 & 385.9 & 18.78 & 0.544 & 0.357 \\
    \rowcolor[HTML]{EDF8FF}
    Ours & \textbf{10.7} & \textbf{92.5} & \textbf{21.64} & \textbf{0.611} & \textbf{0.247} & \textbf{11.2} & \textbf{78.8} & \textbf{20.54} & \textbf{0.586} & \textbf{0.293} & \textbf{12.9} & \textbf{228.9} & \textbf{20.37} & \textbf{0.584} & \textbf{0.301} \\
    \bottomrule
    \end{tabular}%
    }
    }
\end{table*}

\subsection{Main Results}
Table~\ref{tab:main_results} compares video generation across recent driving world models and reports depth results for both specialized depth models and models that jointly predict RGB and depth. We use the baseline results reported in Table~1 of the UniFuture paper~\cite{liang2025unifuture}. For Marigold, we report three settings. The 0-th setting estimates the depth of the observed frame. The 1-st and 12-th settings use depth supervision from the first and twelfth future frames, respectively, to train the corresponding predictors.
Under the standard 25-frame setting, TASC reduces FID from 11.8 to 11.2 and FVD from 99.9 to 78.8 relative to UniFuture. The lower FVD indicates that the generated clips more closely match the distribution of real driving videos. The shared depth branch shows a smaller gain: AbsRel decreases from 8.936 to 8.689, while accuracy at the strictest threshold, $\delta_1$, rises from 91.4 to 92.1. Among the driving world models in Table~\ref{tab:main_results}, TASC achieves the lowest reported FID and FVD, outperforming Vista by 22.7 FVD points and Drive-WM by 43.9.

\emph{Planned ego motion.} Table~\ref{tab:trajectory_complexity} groups nuScenes validation clips by the speed and geometry of the input ego trajectory. We use path-length and speed thresholds of 1.0~m and 0.5~m/s to identify static clips. For moving clips, we identify turns using a heading change of 12 degrees or a lateral-deviation ratio of 0.2, with minimum segment and turning-path lengths of 0.5~m and 1.0~m. The remaining clips form the straight-driving subset. We evaluate the UniFuture and TASC checkpoints from the main 25-frame experiment in Table~\ref{tab:main_results} directly on all three subsets without retraining. TASC outperforms UniFuture on all five metrics in each subset.

\emph{Prediction horizon.} Table~\ref{tab:prediction_horizon} compares TASC and UniFuture on 12-, 25-, and 50-frame clips. We retrain both models separately for the 12- and 50-frame settings and use the main experiment's checkpoints for the 25-frame setting. For the 12- and 50-frame settings, we use only complete front-camera clips and recompute the motion annotations over the full clip. Each input trajectory consists of the initial ego position and four future waypoints sampled at regular time intervals from the recorded ego poses. Under the same sampling and evaluation protocol, TASC outperforms UniFuture on all five video metrics at each clip length.

Taken together, Tables~\ref{tab:main_results}--\ref{tab:prediction_horizon} support the effectiveness of combining fine-grained trajectory control with scene memory. TATC converts sparse waypoints into frame-wise motion tokens, giving the denoiser access to intermediate changes in position and heading. SSME carries appearance and layout cues from the observed frame through the rollout, updating them under the same motion signal. With these two forms of conditioning, TASC improves video quality across motion patterns and retains closer agreement with the recorded scene over longer horizons. 

\begin{figure*}[!t]
\centering
\includegraphics[width=\textwidth]{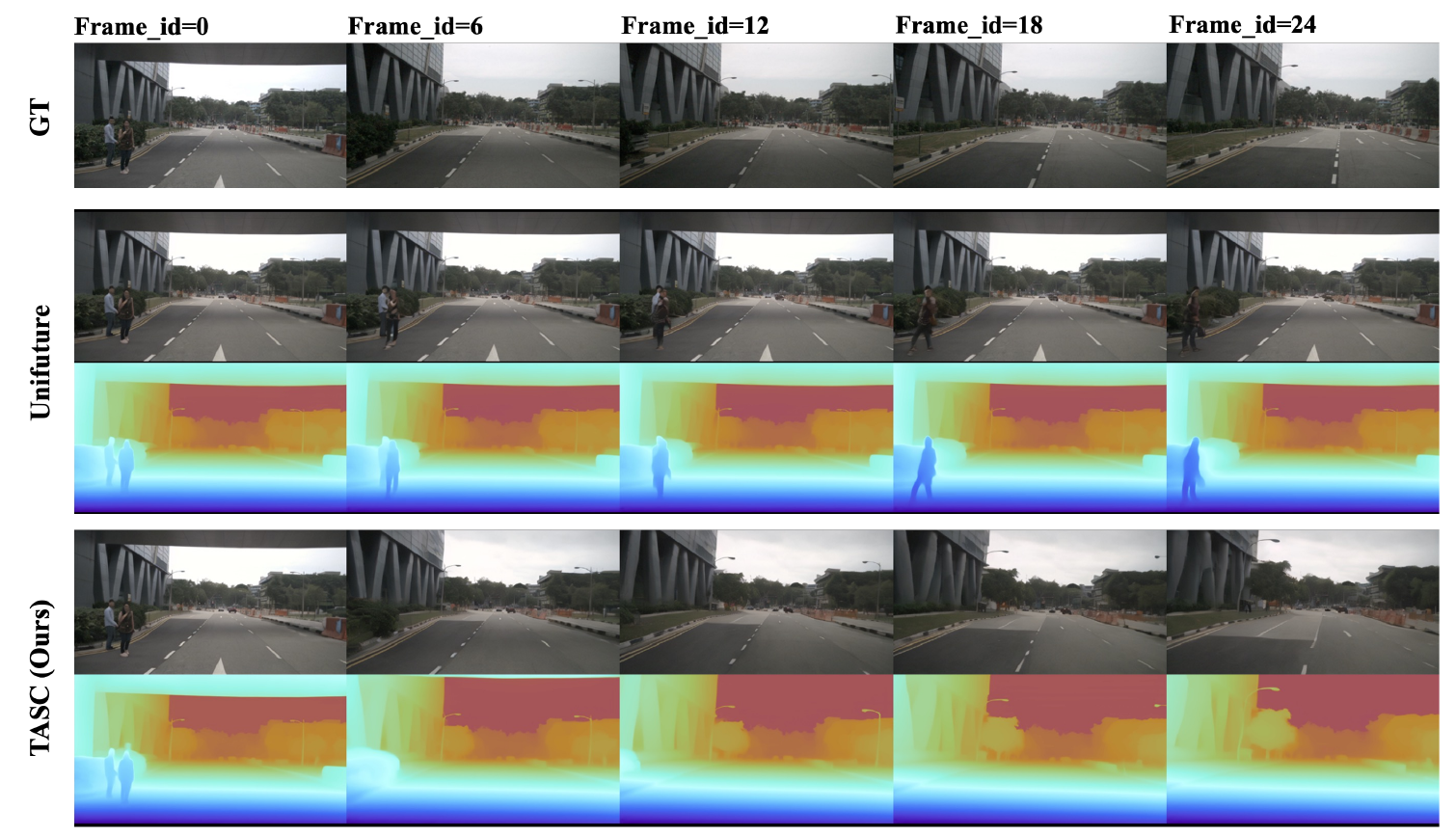}
\caption{Qualitative comparison of future RGB generation and coupled depth prediction. We visualize ground-truth future frames, UniFuture baseline results, and our results. Our method produces future frames that better follow the realized driving trend.}
\label{fig:qualitative_rgb_depth}
\par\medskip
\includegraphics[width=\textwidth]{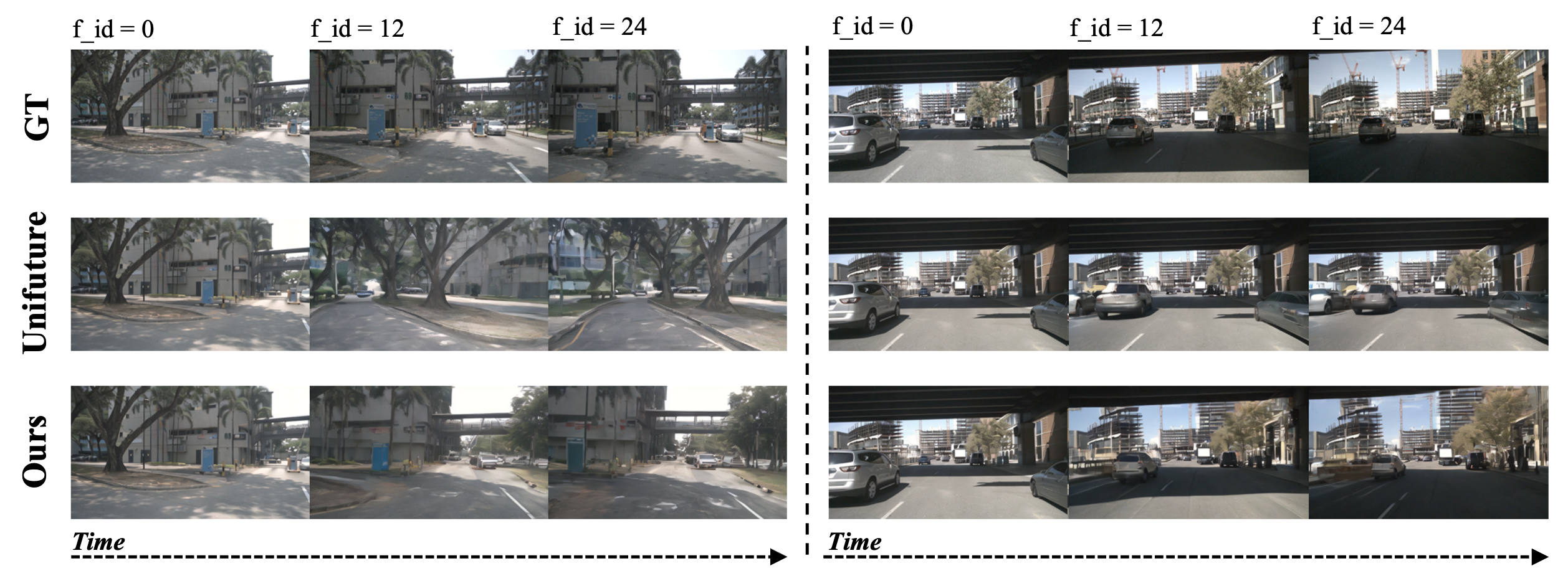}
\caption{Two representative cases illustrating the effects of the proposed trajectory-aware scene evolution. Left: the ground truth and our prediction continue without a left turn, while the UniFuture baseline incorrectly drifts into a left-turn motion. Right: a nearby passing vehicle is severely distorted in the baseline prediction, whereas our method preserves its local semantic-spatial structure more consistently over time.}
\label{fig:qualitative_cases}
\end{figure*}

\subsection{Qualitative Visualization}
We conduct qualitative visualizations to further analyze the performance difference between TASC and the UniFuture baseline. The results are shown in Fig.~\ref{fig:qualitative_rgb_depth}. Although the visual fidelity of the generated frames can appear comparable at first glance, the baseline exhibits clear motion misalignment during rollout: its generated scene content gradually deviates from the actual future trend. In contrast, TASC uses stronger trajectory-guided temporal control, producing future frames whose scene evolution is more consistent with the ground-truth sequence. We also visualize the corresponding depth predictions. The depth maps show that the coupled depth branch preserves reasonable geometric prediction quality under the improved latent dynamics.

We further visualize two representative qualitative cases in Fig.~\ref{fig:qualitative_cases} to demonstrate the effectiveness of the proposed components. In the left case, UniFuture incorrectly drifts into a left-turn motion, while TASC follows the ground-truth future and continues forward. This behavior is consistent with the role of \emph{Time-Aligned Trajectory Conditioning}: by converting sparse future waypoints into frame-wise temporal controls, the model receives a more explicit motion schedule and can better align rollout with the intended driving trend. In the right case, UniFuture strongly distorts a nearby passing vehicle, whereas TASC maintains a more stable local structure over time. This illustrates the effect of \emph{Salient Scene Memory Evolution}, which provides evolving memory cues for salient semantic-spatial patterns and helps reduce appearance drift and deformation during rollout. Together, these cases show that TASC improves both plan-consistent motion prediction and scene-content temporal stability.

\subsection{Ablation Study}\label{sec:memory-ablation}

\begin{table}[t]
    \centering
    \caption{Module-wise ablation of the proposed method. ``TATC'' denotes Time-Aligned Trajectory Conditioning and ``SSME'' denotes Salient Scene Memory Evolution.}
    \label{tab:ablation}
    \footnotesize
    {\renewcommand{\arraystretch}{1.1}
    \resizebox{0.9\columnwidth}{!}{%
    \begin{tabular}{cccccc}
    \toprule
    TATC & SSME & FID $\downarrow$ & FVD $\downarrow$ & AbsRel $\downarrow$ & $\delta_1$ $\uparrow$ \\
    \midrule
    -- & -- & 11.8 & 99.9 & 8.936 & 91.4 \\
    \checkmark & -- & 11.5 & 86.5 & \textbf{8.686} & \textbf{92.2} \\
    -- & \checkmark & 11.5 & 84.8 & 8.893 & 91.7 \\
    \checkmark & \checkmark & \textbf{11.2} & \textbf{78.8} & 8.689 & 92.1 \\
    \bottomrule
    \end{tabular}
    }
    }
\end{table}

\emph{Module ablations.} Table~\ref{tab:ablation} compares TATC and SSME individually and in combination on the UniFuture backbone. TATC encodes sparse waypoints as frame-wise motion tokens, reducing FVD from 99.9 to 86.5. SSME alone reduces FVD to 84.8 by using the planned ego motion to update scene memory throughout the rollout. Combining TATC and SSME further reduces FID to 11.2 and FVD to 78.8, suggesting that frame-wise motion guidance and evolving scene memory make complementary contributions to video generation. For depth prediction, TATC alone yields an AbsRel of 8.686, slightly lower than the value of 8.689 for the full model.

\begin{table}[t]
    \centering
    \caption{Mechanism ablation for temporal alignment and salient scene memory evolution.}
    \label{tab:mechanism_ablation}
    \footnotesize
    {\renewcommand{\arraystretch}{1.1}
    \resizebox{0.9\columnwidth}{!}{%
    \begin{tabular}{lcccc}
    \toprule
    Variant & FID $\downarrow$ & FVD $\downarrow$ & AbsRel $\downarrow$ & $\delta_1$ $\uparrow$ \\
    \midrule
    Predict memory & 11.6 & 99.7 & \textbf{8.63} & \textbf{92.2} \\
    Static memory & 11.9 & 101.0 & 8.93 & 91.1 \\
    Global traj & 11.7 & 94.1 & 8.88 & 91.6 \\
    Ours & \textbf{11.2} & \textbf{78.8} & 8.69 & 92.1 \\
    \bottomrule
    \end{tabular}
    }}
\end{table}

Table~\ref{tab:mechanism_ablation} examines the design of each component. In each comparison with the full model, we vary one mechanism while keeping the design of the other component unchanged. In ``Global traj,'' SSME evolves as in the full model, while the interpolated motion descriptors enter the denoiser as a clip-level condition shared across frames. ``Static memory'' extracts learnable salient scene memory from the conditioning frame but copies it to all future steps without evolution. ``Predict memory'' predicts memory with auxiliary supervision but removes the GRU-based trajectory-driven recurrent update. Frame-wise trajectory alignment reduces FVD from 94.1 with clip-level conditioning to 78.8 in the full model. Both memory variants also yield higher FVD than the full model, supporting the use of trajectory-driven recurrent updates. Predicted memory gives the lowest AbsRel in this comparison, illustrating the difference between agreement with the teacher and fidelity of the generated video.

\begin{figure}[!t]
\centering
\includegraphics[width=0.94\columnwidth]{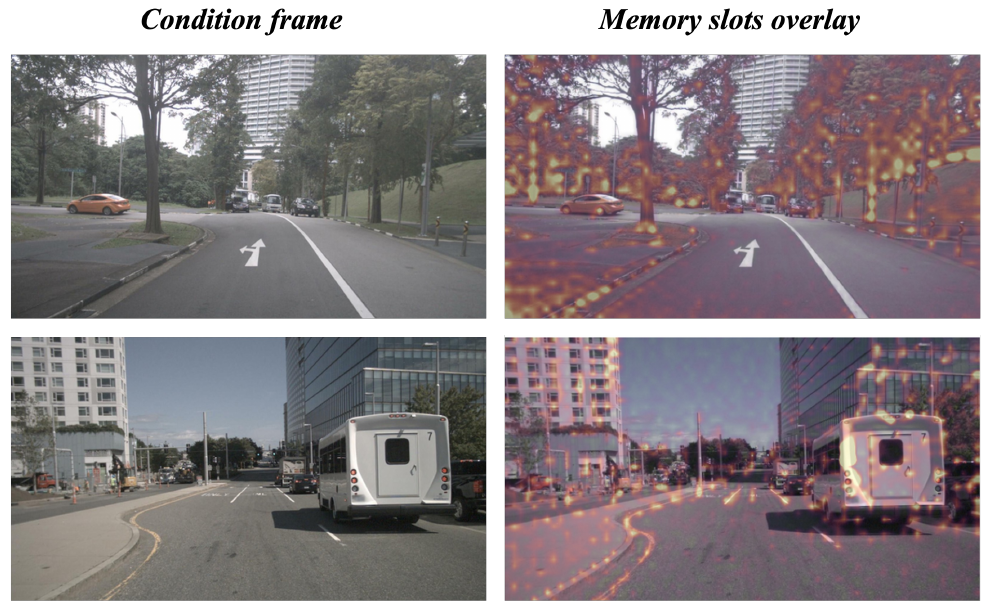}
\caption{Spatial responses of the initial SSME memory slots. Each row shows a conditioning frame (left) and the corresponding slot responses overlaid on the same frame (right).}
\label{fig:memory_slot_vis}
\end{figure}

Fig.~\ref{fig:memory_slot_vis} shows the spatial responses of the learned memory slots before the first recurrent update. Strong responses concentrate along salient edges in the conditioning frame, indicating that the initial slots capture distinctive appearance features of foreground regions and their surroundings. These features provide visual cues for subsequent trajectory-conditioned memory updates.

\begin{table}[t]
    \centering
    \caption{Zero-shot generalization on the Waymo dataset. All models are trained on nuScenes and evaluated on Waymo without finetuning. The sampling list for FID, FVD, and depth contains 160 front-camera clips, each 25 frames long. These clips come from 50 Waymo validation segments.}
    \label{tab:waymo_zero_shot}
    \footnotesize
    {\renewcommand{\arraystretch}{1.25}
    \resizebox{\columnwidth}{!}{%
    \begin{tabular}{lccccccc}
    \toprule
    & \multicolumn{5}{c}{Generation} & \multicolumn{2}{c}{Perception} \\
    \cmidrule(lr){2-6} \cmidrule(lr){7-8}
    Method & FID $\downarrow$ & FVD $\downarrow$ & PSNR $\uparrow$ & SSIM $\uparrow$ & LPIPS $\downarrow$ & AbsRel $\downarrow$ & $\delta_1$ $\uparrow$ \\
    \midrule
    UniFuture & 28.1 & 368.4 & 19.05 & 0.584 & 0.345 & 10.848 & 86.62 \\
    Ours & \textbf{25.3} & \textbf{351.4} & \textbf{19.36} &\textbf{0.589} & \textbf{0.331} & \textbf{10.015} & \textbf{87.91} \\
    \bottomrule
    \end{tabular}
    }
    }
\end{table}

\emph{Generalization experiments.} To test transfer across datasets, we evaluate nuScenes-trained models on the Waymo Open Dataset~\cite{sun2020waymo} without finetuning. This setting is challenging because the model must handle different camera statistics, scene layouts, and driving behaviors without seeing target-domain training videos. Table~\ref{tab:waymo_zero_shot} shows that our method improves over UniFuture across generation, full-reference fidelity, and coupled depth metrics. The result suggests that the proposed temporal control and salient scene memory evolution provide a more general motion- and structure-aware constraint that remains effective when the visual domain changes. Each clip uses the same five-point trajectory interface, including the origin.

\begin{table}[!t]
\centering\caption{Direct generation from fixed 25-frame checkpoints on 200 shared starting frames. Scores include the observed frame.}
\label{tab:fixed}\footnotesize
\setlength{\tabcolsep}{2pt}
\begin{tabular*}{0.985\columnwidth}{@{\extracolsep{\fill}}lrrrrrr@{}}
\toprule
& \multicolumn{2}{c}{12 frames} & \multicolumn{2}{c}{25 frames} & \multicolumn{2}{c}{50 frames}\\
\cmidrule(lr){2-3}\cmidrule(lr){4-5}\cmidrule(l){6-7}
Method & FID $\downarrow$ & FVD $\downarrow$ & FID $\downarrow$ & FVD $\downarrow$ & FID $\downarrow$ & FVD $\downarrow$\\
\midrule
UniFuture & 26.96 & 290.50 & 24.39 & 286.49 & 36.92 & 655.05\\
TASC & \textbf{25.20} & \textbf{248.22} & \textbf{23.57} & \textbf{252.82} & \textbf{36.06} & \textbf{635.85}\\
\bottomrule
\end{tabular*}
\end{table}

We use the same 25-frame checkpoints to generate 12-, 25-, and 50-frame sequences directly from 200 shared starting frames at the original frame interval.
Table~\ref{tab:fixed} reports FID and FVD over all frames at each length. TASC achieves lower FID and FVD than UniFuture at all three lengths. In particular, when the generation horizon is doubled from 25 to 50 frames without retraining, TASC attains an FVD of 635.85, compared with 655.05 for UniFuture. The gains at both 12 and 50 frames indicate better generalization to clip lengths outside the training setting.

\begin{table}[t]
\caption{Adherence to recorded nuScenes plans (5,369 clips per model). Of these, 4,082 UniFuture clips and 4,212 TASC clips meet the scoring criteria. All three errors are computed on their intersection.}
\label{tab:adherence}
\centering\footnotesize
\setlength{\tabcolsep}{2pt}
\renewcommand{\arraystretch}{1.15}
\begin{tabular*}{0.985\columnwidth}{@{\extracolsep{\fill}}lrrrr@{}}
\toprule
Method & \shortstack{Recovered\\paths $\uparrow$} & \shortstack{SA-ADE\\(m) $\downarrow$} & \shortstack{SA-FDE\\(m) $\downarrow$} & \shortstack{N-ADE\\$\downarrow$} \\
\midrule
UniFuture & 4,085 & 0.34 & 0.55 & 0.0304 \\
TASC & \textbf{4,218} & \textbf{0.29} & \textbf{0.43} & \textbf{0.0251} \\
\bottomrule
\end{tabular*}
\end{table}

\emph{Trajectory adherence to recorded plans.} We test whether the motion in a generated video follows the recorded nuScenes ego trajectory. Deep Patch Visual Odometry (DPVO)~\cite{teed2023dpvo} recovers motion from the images alone. Camera calibration places the recovered path in the vehicle coordinate frame at the first observation. Alignment uses these axes throughout the clip and fits only one positive translation scale $s$ to account for monocular scale ambiguity. Let $q_t$ be the recorded position, $a_t$ the recovered camera translation in this frame, and $b_t$ the metric displacement due to rotation about the camera mounting offset. We estimate the scale as
\begin{equation}
 \hat s = \underset{s>0}{\arg\min}\sum_{t=1}^{T-1}
                 \|s a_t+b_t-q_t\|_2^2 .
\end{equation}
We exclude clips in which the ego vehicle is stationary or nearly stationary from trajectory scoring. We also exclude clips with failed trajectory recovery, negligible recovered translation, or a nonpositive scale estimate. SA-ADE averages scale-aligned position errors over future frames; SA-FDE uses the final frame. N-ADE divides each clip's SA-ADE by its reference path length before averaging. Table~\ref{tab:adherence} shows that TASC reduces the mean displacement error by 15.5\% and the endpoint error by 21.8\% on clips scorable for both models. These reductions indicate closer agreement with the recorded motion throughout the rollout and at its endpoint.

\emph{Response to counterfactual plans.} Table~\ref{tab:adherence} evaluates adherence to the recorded plan for each scene. Here we ask whether changing the plan for the same initial image changes the generated motion in the intended direction. For each of 26 starting images, we use the nominal path and two alternatives that share its first segment and then shift to the left or right. For each path, we generate a clip with each of the same three random seeds, yielding 234 clips per model. We recover ego motion with DPVO and compute SA-ADE and SA-FDE against the path supplied to each clip, using the scale alignment described above.

\begin{table}[!ht]
\caption{Response to counterfactual lateral plans. Displacement errors use 233 clips scorable for both models. Bearing-response error uses 232 command pairs scorable for both models.}
\label{tab:counterfactual}
\centering\footnotesize
\setlength{\tabcolsep}{2pt}
\renewcommand{\arraystretch}{1.15}
\begin{tabular*}{0.985\columnwidth}{@{\extracolsep{\fill}}lrrr@{}}
\toprule
Method & \shortstack{SA-ADE\\(m) $\downarrow$} & \shortstack{SA-FDE\\(m) $\downarrow$} & \shortstack{Bearing-response\\error ($^\circ$) $\downarrow$} \\
\midrule
UniFuture & 0.69 & 1.11 & 6.25 \\
TASC & \textbf{0.55} & \textbf{0.84} & \textbf{4.00} \\
\bottomrule
\end{tabular*}
\end{table}

To measure the response to a change of plan, we pair clips generated from the same image and seed under two different commands. For each path, the endpoint bearing is the direction from its origin to its final position. We compare the change in bearing between the two recovered paths with the change between the two commanded paths, taking the absolute angular difference after wrapping it to $[-180^\circ,180^\circ]$. We average each metric within each starting image and then weight the images equally. Table~\ref{tab:counterfactual} shows that TASC reduces the scale-aligned endpoint error from 1.11 to 0.84~m and the bearing-response error from $6.25^\circ$ to $4.00^\circ$. Thus, for these lateral offsets, TASC follows the individual paths more closely and more accurately reproduces the change in direction requested by the plan.

\section{Conclusion}

We presented TASC, a trajectory-aware framework for plan-conditioned driving world models. To address weak temporal use of sparse planning signals, TASC converts future ego waypoints into dense frame-wise trajectory controls. To reduce drift and deformation of salient scene content during rollout, it further evolves compact salient scene memory under the same trajectory dynamics. These two components jointly improve plan-consistent motion prediction and scene-level temporal coherence in latent video diffusion.
Experiments demonstrate that TASC improves future video generation across standard, long-horizon, and trajectory-complexity settings. The coupled geometry-aware prediction branch also improves in the standard setting. The ablations further verify that both temporal trajectory alignment and salient scene memory evolution are necessary for the final performance. We hope this work encourages future driving world models to treat planning signals not as coarse side conditions, but as temporally structured controls for coherent scene evolution.

\bibliographystyle{IEEEtran}
\bibliography{references}
\end{document}